\documentclass[runningheads]{llncs}
\usepackage[T1]{fontenc}
\usepackage[american]{babel}
\usepackage{amsmath,amssymb}
\usepackage{algorithm}
\usepackage{algpseudocode}
\usepackage{booktabs}
\usepackage{tikz}
\usepackage[none]{hyphenat}
\usetikzlibrary{arrows.meta,fit,positioning}
\begin{document}

\title{A Neuro-Symbolic Framework for Knowledge~Graph~Construction from Text}
\author{%
Gandharva Naveen\inst{1} \and
Abdulsobur Oyewale\inst{1,2} \and
Ronit Banerjee\inst{1,3} \and
Aakash Thatte\inst{1} \and
Ananya Ananya\inst{1,4} \and
Ziwei Xu\inst{1} \and
Diego Moussallem\inst{1} \and
Yogesh Kulkarni\inst{1} \and
Tommaso Soru\inst{1,2}}
\authorrunning{Naveen et al.}
\institute{%
DBpedia Association, Leipzig, Germany \and
Liber AI Research, London, UK \and
Keysight Technologies, Kolkata, India \and
Stanford University, CA, USA}
\maketitle

\begin{abstract} % everyone
Large Language Models have recently shown to be able to generate fluent and consistent triples from text.
However, the Knowledge Graph Construction task remains challenging with an underlying ontology and knowledge graph.
In this paper, we present the Neural Extraction Framework (NEF), a hybrid neuro-symbolic pipeline for extracting grounded RDF triples from unstructured text.
NEF decomposes the task into four stages: LLM-based triple extraction, deterministic entity linking through a surface-form index, embedding-based predicate retrieval over the ontology, and an ontology-aware disambiguation step that selects the final grounded triple from validated candidates.
We evaluate NEF on the DBpedia--WebNLG task from the Text2KGBench benchmark, where it achieves a macro F$_1$ of 0.628, outperforming the matched GPT-4o six-shot baseline as well as all the other systems considered in our comparison.
By combining relevant few-shot retrieval, symbolic grounding, and bounded self-correction, our approach yields a practical and reproducible architecture for knowledge graph augmentation.
\end{abstract}

\section{Introduction} % Abdulsobur
Ontology-driven triple extraction has progressed from rule-based semantic parsing pipelines~\cite{augenstein2012lodifier,exner2012entity} to neural sequence-to-sequence extractors such as REBEL and GENRE, as applied in the DBpedia Neural Extraction project. Both families leave the same problem open: the former break down under long-range syntactic dependencies and subtle discourse phenomena, the latter struggle with anaphora and discourse deixis, producing disconnected or type-incorrect triples. Systematic evaluation through the Text2KGBench benchmark~\cite{mihindukulasooriya2023text2kgbench} subsequently confirmed that ontological consistency and hallucination suppression remain unsolved for both open-source and proprietary models under strict schema-conformance requirements.

In this paper, we address these limitations through the \textbf{Neural Extraction Framework (NEF)}, a modular, four-stage pipeline that couples the reasoning capabilities of large generative models with deterministic symbolic grounding. NEF replaces prior extraction modules with a structured LLM prompt that enforces anaphora resolution, typed object annotation, and predicate conciseness before any grounding is attempted. Extracted textual tuples are then processed through a deterministic surface-form index that maps subject and object mentions to ranked DBpedia URIs without generative decoding, a pre-computed embedding index over the full DBpedia ontology that retrieves semantically compatible predicate candidates via cosine similarity, and finally an ontology-aware LLM disambiguation stage that selects the final RDF triple from validated candidate sets while consulting domain and range constraints. By restricting LLM involvement to extraction and candidate selection---rather than URI generation---NEF bounds the failure mode of a hallucinating model to \emph{selection errors} over a pre-defined output space, rather than unconstrained fabrication.

The main contributions of this work are as follows:
\begin{enumerate}
    \item We present the Neural Extraction Framework (NEF), a reproducible design pattern for constrained knowledge graph construction that composes established components, deterministic entity linking, embedding-based predicate retrieval, and ontology-aware selection, into a pipeline in which the LLM never generates URIs.
    \item We show that an asymmetric admission policy, grounding subjects strictly while carrying typed literal objects forward, recovers dates, counts, and measurements that entity-only pipelines discard.
    \item We describe an embedding-based predicate alignment stage over the full DBpedia ontology, paired with a selection pass that consults \texttt{rdfs:domain} and \texttt{rdfs:range} to resolve near-synonyms that cosine similarity alone ranks incorrectly.
  \item We evaluate NEF on the Text2KGBench benchmark~\cite{mihindukulasooriya2023text2kgbench}, improving a matched GPT-4o six-shot baseline from 0.570 to 0.628 macro F1.
\end{enumerate}

\section{Related Work} % Gandharva

Recent advances in large language models (LLMs) have revitalized research in ontology-guided knowledge graph (KG) construction from unstructured text. Traditional pipelines, such as LODifier \cite{augenstein2012lodifier}, established foundational methods by combining deep semantic parsing, named entity recognition, and word sense disambiguation to generate RDF triples linked to DBpedia and WordNet. While influential, these early systems often lacked tight ontological alignment and were not specifically optimized for schema-driven KG augmentation.

A more targeted effort by Exner and Nugues \cite{exner2012entity} demonstrated the feasibility of mapping triples extracted from Wikipedia text directly into the DBpedia ontology. By integrating semantic role labeling and coreference resolution, their system aligned 189{,}000 triples with the DBpedia namespace. However, their approach relied on rigid rule-based modules that frequently struggled with long-range context and nuanced discourse phenomena.

Ananya et al. \cite{ananya2023autonomous} presented an agentic text-to-KG approach in which a large language model coordinates external extraction tools to produce semantic triples from unstructured text. This makes it a relevant precursor to agentic text2kg pipelines, but unlike the studies above, it was not evaluated on Text2KGBench.

The Text2KGBench benchmark \cite{mihindukulasooriya2023text2kgbench} introduced ontology-constrained datasets and hallucination-detection metrics, exposing the persistent difficulty LLMs face in producing type-consistent, grounded outputs. Plu et al. \cite{plu2025text2kgbench} later refined it through Text2KGBench-LettrIA by restructuring the 19 DBpedia-WebNLG domain ontologies and re-annotating sentences under stricter typing guidelines, showing that smaller fine-tuned open-weight models can outperform larger proprietary baselines on cleaner, schema-aligned data.

The DBpedia-WebNLG portion of Text2KGBench has been employed in markedly different ways. \cite{plu2025text2kgbench} re-annotated all 4{,}860 sentences against 19 refined, hierarchically typed ontologies and reported a macro-F1 of 0.88 on entities and 0.83 on object relations for a fine-tuned Mistral-Small-3.2 (24B), outperforming closed-source one-shot baselines such as Gemini~2.5~Pro and gpt-4.1-mini.

Meng et al. \cite{meng2025domain} proposed an end-to-end framework combining domain ontology embeddings with pre-trained language models for joint node recognition and relation extraction, improving KG generation on both Wikidata-TekGen and DBpedia-WebNLG without prompts. Their work shows that explicit ontology structure can guide smaller models effectively, though its focus is end-to-end generation rather than the multi-stage grounding strategy of NEF.

Freeman \cite{freeman2024ontology} studied ontology-guided triplet extraction on Text2KGBench, showing that prompt-based GPT-4o and GPT-3.5-Turbo systems outperform the original baselines and that a fine-tuned REBEL variant can match the stronger GPT results. The thesis also explored beam-search decoding, relational mapping, sentence entailment, and synthetic data generation, demonstrating the value of structured post-processing alongside in-context LLM pipelines, though its emphasis is benchmark performance rather than NEF's explicit multi-stage grounding.

Iga and Silaghi \cite{iga2026assessing} adapted only the sports ontology into a 75-text ``FootballSet'' and probed Mixtral-8x7B, GPT-3.5-Turbo and GPT-4o under the TELeR prompt taxonomy, reaching a best triple-F1 of 0.65--0.69 with one-shot in-context learning while highlighting persistent difficulties with elaborate ontologies, format compliance, and out-of-distribution class types.

Abolhasani et al. \cite{abolhasani2026tracekg} repurposed the same 19 ontologies as an ontology-held-out testbed for TRACE-KG, a schema-induction framework that jointly builds a context-enriched graph and an induced schema; unlike NEF, it treats schema formation as part of the task, emphasising traceability and graph-level coherence over strict ontology alignment.

% Our Neural Extraction Framework (NEF) builds on these efforts by introducing a robust, multi-stage grounding and disambiguation architecture. By replacing prior generation models with Gemini 1.5 Pro, NEF leverages stronger reasoning for complex extraction. NEF also introduces a deterministic surface-form index and embedding-based predicate retrieval for high-precision alignment. In contrast to prior systems, NEF prioritizes ontological validity and scalability, providing a practical framework for large-scale DBpedia augmentation.

\section{Approach}
\label{sec:approach}

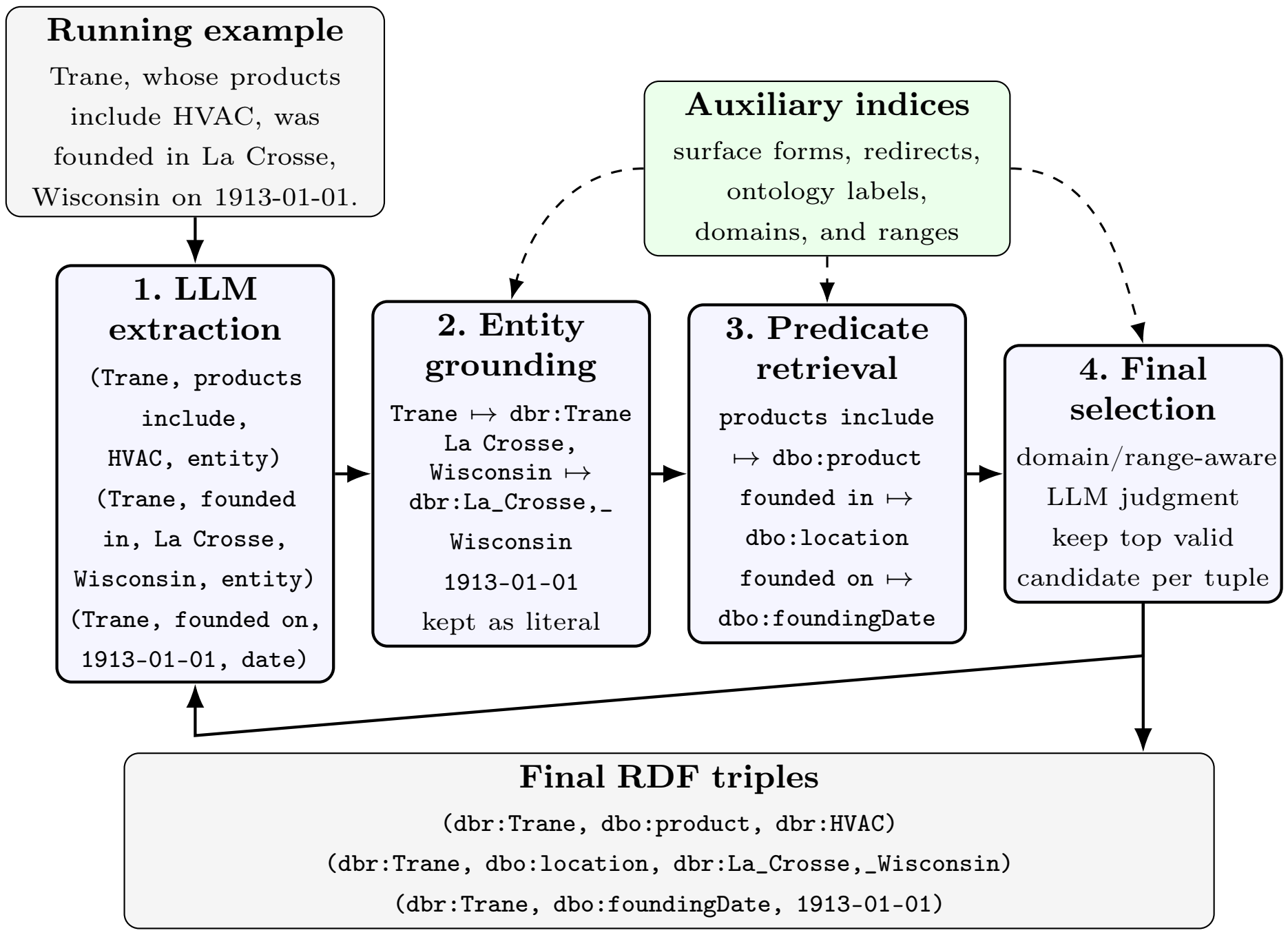
\begin{figure}[htb]
  \centering
  \begin{tikzpicture}[
    >=Latex,
    node distance=0.35cm,
    font=\footnotesize,
    stage/.style={draw, rounded corners, thick, align=center, text width=0.2\textwidth, minimum height=2.15cm, fill=blue!4},
    io/.style={draw, rounded corners, align=center, text width=0.28\textwidth, minimum height=1.15cm, fill=gray!8},
    output/.style={draw, rounded corners, align=center, text width=0.84\textwidth, minimum height=1.15cm, fill=gray!8},
    note/.style={draw, rounded corners, align=center, text width=0.27\textwidth, minimum height=0.95cm, fill=green!8},
    flow/.style={->, thick},
    aux/.style={->, dashed, semithick}
  ]
    \node[stage] (extract) {\textbf{1. LLM extraction}\\[0.15em]
    % Emit typed textual tuples from a structured JSON prompt\\[0.2em]
    {\scriptsize \texttt{(Trane, products include, HVAC, entity)}}\\
    {\scriptsize \texttt{(Trane, founded in, La Crosse, Wisconsin, entity)}}\\
    {\scriptsize \texttt{(Trane, founded on, 1913-01-01, date)}}};

    \node[stage, right=of extract] (link) {\textbf{2. Entity grounding}\\[0.15em]
    % Link mentions with the deterministic surface-form index\\[0.2em]
    {\scriptsize \texttt{Trane} $\mapsto$ \texttt{dbr:Trane}}\\
    {\scriptsize \texttt{La Crosse, Wisconsin} $\mapsto$ \texttt{dbr:La\_Crosse,\_\\Wisconsin}}\\
    {\scriptsize \texttt{1913-01-01} kept as literal}};

    \node[stage, right=of link] (predicate) {\textbf{3. Predicate retrieval}\\[0.15em]
    % Retrieve ontology predicates by cosine similarity in embedding space\\[0.2em]
    {\scriptsize \texttt{products include} $\mapsto$ \texttt{dbo:product}}\\
    {\scriptsize \texttt{founded in} $\mapsto$ \texttt{dbo:location}}\\
    {\scriptsize \texttt{founded on} $\mapsto$ \texttt{dbo:foundingDate}}};

    \node[stage, right=of predicate] (select) {\textbf{4. Final selection}\\[0.15em]
    % Choose the schema-consistent grounded triple from validated candidates\\[0.2em]
    {\scriptsize domain/range-aware LLM judgment}\\
    {\scriptsize keep top valid candidate per tuple}};

    \node[io, above=0.45cm of extract] (input) {\textbf{Running example}\\[0.1em]
    {\scriptsize Trane, whose products include HVAC, was founded in La Crosse, Wisconsin on 1913-01-01.}};

    \node[note, above=0.45cm of predicate] (ontology) {\textbf{Auxiliary indices}\\[0.1em]
    {\scriptsize surface forms, redirects, ontology labels, domains, and ranges}};

    \node[draw=none, rounded corners, inner sep=3pt, fit=(extract) (link) (predicate) (select), label={[align=left]below:\textbf{}}] (framework) {};

    \node[output, below=0.55cm of framework] (kg) {\textbf{Final RDF triples}\\[0.1em]
    {\scriptsize \texttt{(dbr:Trane, dbo:product, dbr:HVAC)}}\\
    {\scriptsize \texttt{(dbr:Trane, dbo:location, dbr:La\_Crosse,\_Wisconsin)}}\\
    {\scriptsize \texttt{(dbr:Trane, dbo:foundingDate, 1913-01-01)}}};

    \draw[flow] (input) -- (extract);
    \draw[flow] (extract) -- (link);
    \draw[flow] (link) -- (predicate);
    \draw[flow] (predicate) -- (select);
    \draw[flow] (select.south) -- (select.south |- kg.north);
    \draw[flow] (select.south) -- ++(0,-0.5)
      -- node[below] {\scriptsize}
        ([yshift=-0.5cm]extract.south)
      -- (extract.south);

    \draw[aux] (ontology) -- (predicate);
    \draw[aux] (ontology.west) to[out=180,in=75] (link.north);
    \draw[aux] (ontology.east) to[out=0,in=105] (select.north);

  \end{tikzpicture}
  \caption{The NEF pipeline applied to the running example: an LLM
  extracts typed tuples, a surface-form index grounds entities while
  literals pass through, embeddings retrieve predicate candidates, and
  an ontology-aware LLM selects the final triple.}
  \label{fig:nef-pipeline}
\end{figure}

The Neural Extraction Framework (NEF) is a four-stage pipeline that
transforms raw unstructured text into ontology-grounded RDF triples by
combining generative reasoning, deterministic symbolic lookup, and
vector-space retrieval. Figure~\ref{fig:nef-pipeline} gives an overview:
(1)~LLM-based triple extraction, (2)~deterministic entity linking
against a DBpedia surface-form index, (3)~embedding-based predicate
retrieval over the DBpedia ontology, and (4)~a neural--symbolic
disambiguation stage that commits to a final, provenance-annotated RDF
triple.

\paragraph{Running example.} Throughout this section we illustrate each
stage on the sentence
\textit{``Trane, whose products include HVAC, was founded in La Crosse,
Wisconsin on 1913-01-01.''}
This single sentence exercises every mechanism in the pipeline: an
implicit coreference that must be resolved before extraction
(\emph{whose} $\to$ \emph{Trane}), a subject mention whose surface form
is ambiguous across five DBpedia resources (the manufacturer, two
Norwegian sports clubs, a city in Kristiansand, and the jazz musician
John Coltrane), an acronym whose canonical URI differs from its
surface spelling (\emph{HVAC} also indexes \texttt{dbr:High\_voltage}),
a multi-token toponym containing a comma (\emph{La Crosse, Wisconsin}),
a typed date literal (\emph{1913-01-01}) that must never be linked to a
DBpedia resource, and a pair of textual predicates (\emph{founded in},
\emph{founded on}) whose top cosine match in the ontology index is
incorrect unless domain/range metadata is consulted.

\subsection{Stage 1: LLM-based Triple Extraction}
\label{sec:approach:extract}

\paragraph{Problem statement.}
Let $D = (s_1, \dots, s_n)$ be an input document partitioned into
sentences with $s_i \in \Sigma^\ast$, the set of token sequences over a
vocabulary $\Sigma$. The goal of extraction is to
produce a set of typed textual tuples
\begin{equation}
\tilde{T}(D) = \bigl\{ (\tilde{s}, \tilde{p}, \tilde{o}, \tau, c)
\;\big|\; \tilde{s}, \tilde{p}, \tilde{o} \in \Sigma^\ast,\;
\tau \in \mathcal{T}_{\text{obj}},\; c \in [0, 1] \bigr\},
\label{eq:tilde-t}
\end{equation}
where $\mathcal{T}_{\text{obj}} = \{\texttt{entity}, \texttt{literal},
\texttt{number}, \texttt{date}\}$ is the object-type tag space and $c$
is a self-reported confidence. Each tuple must also satisfy the
well-formedness constraint
\begin{equation}
1 \leq |\tilde{p}| \leq 4
\quad \text{and} \quad
c \geq \theta_c,
\label{eq:wellformed}
\end{equation}
with token-count $|\cdot|$ and minimum confidence
$\theta_c = 0.5$.

\paragraph{Model and prompt.}
NEF instantiates extraction with a large language model $f_{\text{ext}}$
(GPT-4o in our main experiments; the implementation is model-agnostic and
supports alternative reasoners such as Qwen-2.5-72B-Instruct via a
pluggable abstraction over OpenRouter). Unlike earlier extractors based
on REBEL or LLaMA, $f_{\text{ext}}$ is invoked with a structured JSON
prompt that enforces, through in-context instructions:
\begin{enumerate}
  \item \textbf{Casing preservation.} Subjects and objects must be
  written exactly as they appear in $s_i$; downstream entity linking
  relies on surface form.
  \item \textbf{Anaphora and discourse deixis.} Unambiguous pronouns
  and relativisers (\emph{he}, \emph{she}, \emph{it}, \emph{this},
  \emph{whose}, \emph{there}, etc.) are resolved to the referent
  before triple generation; ambiguous cases are left un-extracted
  rather than guessed.
  \item \textbf{Predicate conciseness.} $\tilde{p}$ is restricted to
  one--four tokens (e.g.\ ``founded in'', ``wrote'', ``includes''),
  which stabilises the cosine-retrieval stage.
  \item \textbf{Typed objects.} Each tuple carries an explicit object
  tag $\tau$; dates are normalised to \texttt{YYYY-MM-DD} and
  numbers are stripped of thousands separators.
  % \item \textbf{JSON-only output.} No prose, no Markdown fences;
  % malformed output is rejected at the parsing layer.
  \item \textbf{Completeness pass.} To maximise coverage, the LLM performs a completeness pass to recover triples missed in the initial analysis.
\end{enumerate}

\paragraph{Running example.}
Applying $f_{\text{ext}}$ to our sentence yields three typed tuples,
\begin{align*}
\tilde{T} = \Bigl\{ &
(\text{``Trane''}, \text{``products include''}, \text{``HVAC''}, \texttt{entity}, 1.00),\\
& (\text{``Trane''}, \text{``founded in''}, \text{``La Crosse, Wisconsin''}, \texttt{entity}, 1.00),\\
& (\text{``Trane''}, \text{``founded on''}, \text{``1913-01-01''}, \texttt{date}, 1.00)
\Bigr\}.
\end{align*}
All three tuples satisfy Eq.~\eqref{eq:wellformed}: each predicate is
at most four tokens, each confidence exceeds $\theta_c$, and the date
is returned in normalised form. The relativiser \emph{whose} has been
resolved to \emph{Trane} so that the three tuples share a single
subject; the multi-token toponym \emph{La Crosse, Wisconsin} has been
kept as one mention rather than split at the comma.

\subsection{Stage 2: Entity Linking and Normalisation}
\label{sec:approach:el}

\paragraph{Problem statement.}
\emph{Entity linking} maps a mention $m = (w_1, \dots, w_N) \in
\Sigma^\ast$ to a ranked list of DBpedia resources
\begin{equation}
\mathrm{EL}(m) = \bigl[ (e_1, s_1), \dots, (e_k, s_k) \bigr],
\quad e_i \in \mathcal{R},\; s_i \in [0, 1],\; s_1 \geq \cdots \geq s_k.
\label{eq:el}
\end{equation}
NEF implements $\mathrm{EL}$ \emph{deterministically}: given the same
mention and index, it always returns the same ranking.

\paragraph{Grounding.}
Let $\Phi : \Sigma^\ast \to \{\mathcal{R} \to \mathbb{N}\}$ be the
surface-form index mapping a surface form to candidate URIs with
empirical co-occurrence counts, and let
$\rho : \mathcal{R} \to \mathcal{R}$ be the redirect relation with fixpoint $\rho^\ast$. For an extracted mention $m$
the linker first queries the exact surface form; only if that returns
no candidates does it fall back to a small, deterministic variant set
$\mathcal{V}(m)$ that includes case variants, underscore-normalised
forms, and article-stripped forms. The resulting lookup set is
\begin{equation}
\mathcal{C}(m) =
\begin{cases}
\{m\}, & \text{if } \Phi(m) \neq \emptyset,\\
\mathcal{V}(m), & \text{otherwise,}
\end{cases}
\label{eq:candidateset}
\end{equation}
which preserves alignment with the LLM output whenever possible but
still recovers entities whose DBpedia keys differ only by superficial
formatting. Support for each canonicalised candidate is aggregated as
\begin{equation}
n(e \mid m) = \sum_{v \in \mathcal{C}(m)} \Phi(v)\bigl(\rho^\ast(e)\bigr),
\label{eq:counts}
\end{equation}
and scored relative to the best-supported canonical form,
\begin{equation}
s(e \mid m) = \frac{n(e \mid m)}{\displaystyle \max_{e' \in \mathcal{R}} n(e' \mid m)},
\quad
\mathrm{EL}(m) = \text{top-}k \bigl\{ (e, s(e \mid m)) : s(e \mid m) \geq \theta_{\text{el}} \bigr\},
\label{eq:el-score}
\end{equation}
with $\theta_{\text{el}} = 0.01$ and $k = 5$. Before canonicalisation,
redirect chasing is bounded to the top $k_{\text{raw}} = 20$ raw URI
candidates returned by $\Phi$, which caps worst-case latency on highly
ambiguous mentions without materially changing the head of the ranking.
An LRU cache keeps the stage sub-millisecond on warm inputs. When an
extracted mention is a bare four-digit year it bypasses $\Phi$ entirely
and is minted directly as \texttt{dbr:<year>}.

\paragraph{Agentic repair.}
If an entity-typed mention still yields no candidates after exact and
variant lookup, NEF performs one bounded repair step that proposes a
shorter corrected surface form from the sentence context and then
re-runs the deterministic linker. We write the augmented linker as
\begin{equation}
\mathrm{EL}^{+}(m, s) =
\begin{cases}
\mathrm{EL}(m), & \text{if } \mathrm{EL}(m) \neq \emptyset,\\
\mathrm{EL}(r(m, s)), & \text{if } \mathrm{EL}(m) = \emptyset \text{ and } \mathrm{EL}(r(m, s)) \neq \emptyset,\\
\emptyset, & \text{otherwise,}
\end{cases}
\label{eq:el-plus}
\end{equation}
where $r(m, s)$ is a single repair call constrained to output only a
minimal replacement surface form. This lets the pipeline recover from
LLM hallucinations such as
\texttt{AWH\_Engineering\_College\_at\_Kerala} without ever allowing the
model to generate final DBpedia URIs directly.

\paragraph{Admission policy.}
The filter is asymmetric between subject and object. A textual tuple
$(\tilde{s}, \tilde{p}, \tilde{o}, \tau, c)$ is admitted to stage~3 iff
\begin{equation}
\mathrm{EL}^{+}(\tilde{s}, s) \neq \emptyset
\quad \text{and} \quad
\bigl( \tau \in \{\texttt{literal}, \texttt{number}, \texttt{date}\}
\;\lor\; \mathrm{EL}^{+}(\tilde{o}, s) \neq \emptyset \bigr).
\label{eq:admission}
\end{equation}
In other words, subjects must always be grounded in $\mathcal{R}$;
objects may either be grounded or carried forward as typed literals in
$\mathcal{L}$. This preserves recall on triples whose object is a
date, count, or measurement---a class of fact that infobox-driven KGs
rely on heavily but that prior neural extractors routinely lose.

\paragraph{Running example.}
For the three tuples from Stage~1,

\begin{align*}
\mathrm{EL}(\text{``Trane''})
  &= \bigl[(\texttt{dbr:Trane}, 1.00),\; (\texttt{dbr:SK\allowbreak\_Trane}, 0.30),\\
  &\qquad (\texttt{dbr:John\allowbreak\_Coltrane}, 0.21),\\
  &\qquad (\texttt{dbr:Trane\allowbreak\_(Kristiansand)}, 0.12),\\
  &\qquad (\texttt{dbr:Sportsklubben\allowbreak\_Trane}, 0.02)\bigr],\\
\mathrm{EL}(\text{``HVAC''})
  &= \bigl[(\texttt{dbr:Heating,ventilation,}\allowbreak
            \texttt{and\_air\_conditioning}, 1.00),\\
  &\qquad (\texttt{dbr:High\_voltage}, 0.02)\bigr],\\
\mathrm{EL}(\text{``La Crosse, Wisconsin''})
  &= \bigl[(\texttt{dbr:La\allowbreak\_Crosse\allowbreak\_Wisconsin}, 1.00)\bigr],\\
\text{literal path:}\quad
  &\text{``1913-01-01''} \longmapsto \text{``1913-01-01''}^{\wedge\wedge}\texttt{xsd:date}.
\end{align*}

The subject mention \emph{Trane} has five candidate senses but the
target manufacturer is decisively top-ranked under
Eq.~\eqref{eq:el-score}; the acronym mention \emph{HVAC} is similarly
resolved against the alternative sense \texttt{dbr:High\_voltage}. The
comma-containing toponym resolves to a single DBpedia resource after
the exact-match lookup of Eq.~\eqref{eq:candidateset}, and the date
object skips $\Phi$ altogether under Eq.~\eqref{eq:admission}. All
three tuples are admitted to Stage~3.

\subsection{Stage 3: Predicate Embedding and Alignment}
\label{sec:approach:pred}

\paragraph{Problem statement.}
\emph{Predicate alignment} maps a textual relation phrase
$\tilde{p} \in \Sigma^\ast$ to a ranked list of ontology predicates
$\mathrm{PR}(\tilde{p}) = [(p_1, \sigma_1), \dots, (p_k, \sigma_k)]$
with $p_i \in \mathcal{P}$ and cosine similarity scores
$\sigma_i \in [-1, 1]$.
Unlike entity linking, predicates are aligned by \emph{semantic
similarity}: the same relation can be phrased in many surface forms
(``founded in'', ``was established in'', ``originated from''), and the
ontology itself carries rich textual evidence in
\texttt{rdfs:label} and \texttt{rdfs:comment}.

\paragraph{Index construction.}
Let $\phi : \Sigma^\ast \to \mathbb{R}^d$ be the
\texttt{gemini-embedding-001} sentence encoder with $d = 768$. For each
$p \in \mathcal{P}$ we construct an embedding input
\begin{equation}
\lambda(p) = \text{``predicate: ''} \oplus \mathrm{split}(\mathrm{local}(p))
\oplus \text{``. label: ''} \oplus \ell(p)
\oplus \text{``. comment: ''} \oplus \kappa(p),
\label{eq:pred-text}
\end{equation}
where $\mathrm{local}(p)$ extracts the URI local name,
$\mathrm{split}(\cdot)$ performs a mechanical camel-case split, and
$\ell(p)$, $\kappa(p)$ are the English \texttt{rdfs:label} and
\texttt{rdfs:comment} respectively (empty strings if absent). We then
pre-compute
\begin{equation}
E \in \mathbb{R}^{|\mathcal{P}| \times d},
\qquad E_{i,:} = \phi(\lambda(p_i)),
\qquad \tilde{E}_{i,:} = E_{i,:} / \lVert E_{i,:} \rVert_2.
\label{eq:E}
\end{equation}
In our current deployment $|\mathcal{P}| = 2{,}889$, covering every
\texttt{rdf:Property} declared in the DBpedia ontology with an English
label.

\paragraph{Query-time retrieval.}
At runtime, given $\tilde{p}$ together with the subject mention,
object mention, and object-type tag from Stage~1, NEF builds a
single retrieval string in the same
\texttt{predicate}/\texttt{label}/\texttt{comment} style as Eq.~(9),
substituting the natural-language phrase for the ontology local name
and appending those Stage~1 hints. Let $q$ be the $\ell_2$-normalised
encoding of this string. The similarity vector
$\sigma = \tilde{E} q \in \mathbb{R}^{|\mathcal{P}|}$ is obtained by
one dense product, implemented over a FAISS
index~\cite{douze2025faiss} for top-$k_1$ search with $k_1 = 10$.
The shortlist is then re-ranked with lightweight ontology-aware
features: token overlap between $\tilde{p}$ and each candidate
label, and compatibility of the candidate's \texttt{rdfs:range} with
the object type. The top-$k_2$ ($k_2 = 5$) are passed to Stage~4.
A candidate is \emph{confident} iff its re-ranked score satisfies
$\sigma_i \geq \theta_p$, with default $\theta_p = 0.5$.

\paragraph{Running example.}
With $k = 5$, the three relation phrases produce (showing URIs
abbreviated to their local names)
\begin{align*}
\mathrm{PR}(\text{``products include''}) &= \bigl[
  (\texttt{produces}, 0.653),
  (\texttt{product}, 0.644),
  (\texttt{provides}, 0.639),\\
& \phantom{= \bigl[\;}
  (\texttt{production}, 0.612),
  (\texttt{discontinued}, 0.612) \bigr],\\
\mathrm{PR}(\text{``founded in''}) &= \bigl[
  (\texttt{foundingYear}, 0.717),
  (\texttt{foundingDate}, 0.698),
  (\texttt{foundedBy}, 0.645),\\
& \phantom{= \bigl[\;}
  (\texttt{foundationPlace}, 0.632),
  (\texttt{foundation}, 0.631) \bigr],\\
\mathrm{PR}(\text{``founded on''}) &= \bigl[
  (\texttt{basedOn}, 0.691),
  (\texttt{foundation}, 0.682),
  (\texttt{foundingYear}, 0.670),\\
& \phantom{= \bigl[\;}
  (\texttt{foundationPlace}, 0.661),
  (\texttt{foundingDate}, 0.655) \bigr].
\end{align*}
Observe that the cosine top-1 is not the correct predicate for
\emph{founded in} (\texttt{foundingYear}, a gYear-valued relation)
or for \emph{founded on} (\texttt{basedOn}). For \emph{products include},
cosine and schema agree: \texttt{dbo:produces} is both top-1 by similarity
and type-compatible with the linked object. All three candidate sets
clear $\theta_p$, so Stage~4 resolves the remaining mismatches between
lexical similarity and schema validity.

\subsection{Stage 4: Disambiguation and Final Triple Construction}
\label{sec:approach:disambig}

\paragraph{Problem statement.}
Given the source sentence $s \in D$, the top-$k$ subject candidates
$E_s = \mathrm{EL}(\tilde{s})$, the top-$k$ object candidates $E_o$
(either $\mathrm{EL}(\tilde{o})$ or a singleton literal set
$\{(\tilde{o}, 1.0)\}$), and the confident predicate candidates
$P^\uparrow = \{(p_i, \sigma_i) \in \mathrm{PR}(\tilde{p}) : \sigma_i \geq \theta_p\}$,
the disambiguator selects
\begin{equation}
f_{\text{dis}}(s, E_s, E_o, P^\uparrow, \mu) \longrightarrow
(e^\star, p^\star, o^\star) \in \mathcal{T} = \mathcal{R} \times \mathcal{P} \times (\mathcal{R} \cup \mathcal{L}),
\label{eq:disambig}
\end{equation}
where $\mu : \mathcal{P} \to (\text{label} \times \text{domain} \times \text{range})$
supplies the ontology metadata for each predicate. When
$P^\uparrow = \emptyset$ the candidate tuple is \emph{withheld} and no
triple is emitted. This preserves precision on the augmented graph at
the cost of recall while keeping the output space within
$\mathcal{T}$.

\paragraph{Neural--symbolic selection.}
$f_{\text{dis}}$ is implemented by a second LLM pass with a JSON-only
protocol. The prompt lists each $p \in P^\uparrow$ together with its
\texttt{rdfs:label}, \texttt{rdfs:domain}, and \texttt{rdfs:range}, and
it indexes $E_s, E_o$ so that the model returns
$\{\text{subject\_index}, \text{predicate (URI)}, \text{object\_index}\}$
rather than free text. A post-parse validator enforces
$p^\star \in \pi_1(P^\uparrow)$,
$\text{subject\_index} \in \{0, \dots, |E_s|-1\}$, and analogously for
the object; out-of-range outputs are clamped. Two symbolic safeguards
are then applied: (i)~\emph{role-swap guard}---if the selected subject
URI belongs only to the object pool and vice versa, they are
exchanged; (ii)~\emph{collision guard}---if $e^\star = o^\star$ and
$|E_o| > 1$, $o^\star$ is replaced by the top-ranked alternative.

\paragraph{Running example.}
The judge receives the three Stage-3 outputs together with ontology
metadata and commits
\begin{align*}
& \bigl\langle \texttt{dbr:Trane},\; \texttt{dbo:produces}, \\
& \qquad \texttt{dbr:Heating,\_ventilation,\_and\_air\_conditioning} \bigr\rangle \\
& \qquad\qquad [\sigma = 0.653,\; \text{rank } 1/5],\\[3pt]
& \bigl\langle \texttt{dbr:Trane},\; \texttt{dbo:foundationPlace},\;
  \texttt{dbr:La\_Crosse,\_Wisconsin} \bigr\rangle \\
& \qquad\qquad [\sigma = 0.632,\; \text{rank } 4/5],\\[3pt]
& \bigl\langle \texttt{dbr:Trane},\; \texttt{dbo:foundingDate},\;
  \text{``1913-01-01''}^{\wedge\wedge}\texttt{xsd:date} \bigr\rangle \\
& \qquad\qquad [\sigma = 0.845,\; \text{rank } 1/5].
\end{align*}
Three features of this output are worth highlighting. First, for
\emph{founded in La Crosse, Wisconsin} the judge reaches down to
rank~4 to select \texttt{dbo:foundationPlace} (domain
\texttt{Organisation}, range \texttt{Place}); the three higher-ranked
candidates are rejected because their declared ranges
(\texttt{gYear}, \texttt{xsd:date}, \texttt{Person}) are incompatible
with the linked object
\texttt{dbr:La\allowbreak\_Crosse,\allowbreak\_Wisconsin}. Second,
the date literal for \emph{founded on} survives end-to-end: the LLM
never had the option to coerce ``1913-01-01'' into a spurious
\texttt{dbr:} resource, a common failure mode of prior REBEL + GENRE
pipelines. Third, for \emph{products include} cosine and schema agree
at rank~1, demonstrating that the judge does not gratuitously override
the retriever when the top candidate is already type-valid. One of
the three selected predicates falls below cosine top-1, illustrating
that cosine similarity alone is insufficient when domain/range
constraints disambiguate near-synonyms.

\subsection{Design Rationale}
\label{sec:approach:rationale}

Three design choices shape NEF's behaviour.
\begin{description}
  \item[Bounded symbolic grounding.] Stage~2 ranking is deterministic
  (Eq.~\eqref{eq:el-score}); the single generative fallback
  (Eq.~\eqref{eq:el-plus}) influences only the surface form passed to
  the linker, never the final URI space.
  \item[Asymmetric admission.] The entity/literal split of
  Eq.~\eqref{eq:admission} retains measurement style facts---dates,
  counts, durations---that entity-only pipelines silently drop.
  \item[Ontology-aware neural judgement.] Stage~4 is the only place
  the LLM sees domain and range, and it selects from pre-validated
  candidate sets, bounding model errors to \emph{selection} rather
  than \emph{fabrication}.
\end{description}

\section{Evaluation} % Tommaso
\label{sec:eval}

\subsection{Benchmark and Setup}

We evaluate NEF on the DBpedia--WebNLG task of Text2KGBench~\cite{mihindukulasooriya2023text2kgbench}, which provides 19 per-domain ontologies (\emph{e.g.} \textsf{university}, \textsf{building}, \textsf{meanoftransportation}) together with disjoint training and test splits. Each test sentence is paired with a single ontology that constrains the set of allowed predicates; the gold set comprises 2{,}014 test sentences across the 19 domains. 
The benchmark stores triples in a custom JSON form $\{\textsf{sub}, \textsf{rel}, \textsf{obj}\}$ where entity surface forms are underscore-joined like local names in a URI (\emph{e.g.}\ \texttt{AWH\_Engineering\_College}) and literals are wrapped in double quotes; \texttt{rel} must be drawn from the predicate identifiers (\texttt{pid}) declared by the relevant ontology JSON. 
We score with the standard exact-triple-match Precision, Recall, and F$_1$, and report \emph{macro} averages\footnote{Adopting the same metric found in related work.} over the 19 domains throughout. 
We chose the original Text2KGBench over its LettrIA variant~\cite{plu2025text2kgbench} because it offers more prior approaches for comparison.
Unless stated otherwise, results are produced with GPT-4o~\cite{gpt4o} accessed through the OpenAI API at temperature~$0$, with extraction parallelised at four concurrent sentences. 
The surface-form index used by the agent was built using Redis and contains the entity-link counts derived from Wikipedia anchor text against DBpedia~\cite{dbpedia2015}.
For reproducibility, the source code of NEF can be found on Github.\footnote{\url{https://github.com/LiberAI/neural-extraction-framework}}
% For reproducibility, we uploaded the source code of NEF to an anonymous bucket.\footnote{\url{https://anonymous-folder.s3.eu-west-1.amazonaws.com/Neural\_Extraction\_Framework\_-\_KGSWC2026.zip}}

\subsection{Adapting NEF to DBpedia--WebNLG}
\label{sec:adapt}

Although NEF is dataset-agnostic, the DBpedia--WebNLG conventions require the following adaptations relative to a generic RDF extraction pipeline:

\begin{enumerate}
\item \emph{Ontology-bounded predicate vocabulary.} For each test sentence we expand the system prompt with the predicates of the matching ontology (its \texttt{pid}, \texttt{label}, \texttt{domain}, and \texttt{range}) so the model emits only \texttt{rel}s that are valid for the target schema. A short clause biases the model towards the most specific predicate when several apply (\emph{e.g.}\ \texttt{city}/\texttt{state}/\texttt{country} over the generic \texttt{location}). 
% Because the predicate is thus fixed at extraction time, Stage 3 retrieval and the predicate-selection component of Stage 4 are inactive in this setting; Stage 4 performs entity disambiguation only. 
\item \emph{Surface-form output schema.} Subjects and entity-typed objects are emitted as underscore-joined surface forms rather than full URIs; literals are emitted as quoted strings. The extraction prompt makes this format explicit and the few-shot examples reinforce it in context.
\item \emph{Entity-versus-literal decisions via surface-form index.} Per Text2KGBench convention, an entity-typed object whose surface form is not present in DBpedia is recorded as a quoted string literal (\emph{e.g.}\ \texttt{director: "Dr. G. P. Prabhukumar"}), not as an underscored entity. We delegate this decision to the surface-form index grounding step: when a surface form returns no candidates, the object is wrapped as a literal; otherwise it is grounded to the disambiguated entity name.
\end{enumerate}

\subsection{Few-shot Configuration}
\label{sec:fewshot}

To match the in-context configuration of the principal prior baseline~\cite{freeman2024ontology}, we use a 6-shot prompt against GPT-4o. 
Where the baseline draws six fixed examples per domain, we instead retrieve the six demonstrations \emph{per test sentence} from the matching training split, using BM25 ranking with Maximal Marginal Relevance (MMR) for diversification:
\[
\mathrm{MMR}(d_i) \;=\; \lambda\, \widetilde{\mathrm{BM25}}(d_i, q) \;-\; (1-\lambda)\, \max_{d_j \in S}\,\mathrm{Jaccard}(d_i, d_j),
\]
where $q$ is the test sentence, $S$ is the set of already-selected examples, $\widetilde{\mathrm{BM25}}$ is BM25 normalised to $[0,1]$ via division by the per-query maximum, and Jaccard is computed over the same lower-cased alphanumeric tokenisation. 
We use $\lambda=0.5$; ablations on three pilot domains (Table~\ref{tab:ablation}) showed that this setting outperforms both random sampling and pure BM25 ($\lambda=1.0$) in macro F$_1$.\footnote{Ablation results are provided in the attached source archive.}
Because each domain's training set is small and topically homogeneous (\emph{e.g.}\ many sentences re-describe the same handful of universities), MMR is essential: pure BM25 frequently returns six near-duplicate examples about a single subject, suppressing predicate variety and biasing the model toward an over-fitted slate of predicates.

\subsection{Main Results}
\label{sec:results}

In Table~\ref{tab:ablation}, we report the ablation study on three DBpedia--WebNLG domains of Text2KGBench
(266 test sentences from \texttt{1\_university}, \texttt{4\_building} and
\texttt{11\_meanoftransportation}). The top block reports run-to-run variance of the
random few-shot baseline over three sampling seeds; the bottom block is cumulative,
each row adding one component to the row above it. $\Delta$ is the change in macro F1
against the seed mean. All figures are exact-match triple scores computed by
\texttt{score.py}; leading zeros are omitted and the best value in each
column is set in bold.
The completeness pass trades precision for recall: it raises micro recall
marginally (.599 to .600) at a cost of 3.8 points of precision, yielding a net
macro F$_1$ decrease on these three domains. We retain it in the full system
because the pilot domains under-represent multi-triple sentences, where
recovering missed triples matters more.

\begin{table}[h]
  \centering
  \small
  \setlength{\tabcolsep}{3.5pt}
  \caption{Ablation on three DBpedia--WebNLG domains of Text2KGBench.}
  \label{tab:ablation}
  \begin{tabular}{@{}lccc@{\hskip 7pt}ccc@{\hskip 7pt}cc@{}}
    \toprule
    & \multicolumn{3}{c}{Per-domain F1} & \multicolumn{3}{c}{Micro-average}
    & \multicolumn{2}{c}{Macro} \\
    \cmidrule(lr){2-4} \cmidrule(lr){5-7} \cmidrule(l){8-9}
    Configuration & Univ. & Build. & Transp. & P & R & F1 & F1 & $\Delta$ \\
    \midrule
    Random few-shot (seed 0) & .597 & .606 & .439 & .550 & .553 & .551 & .547 & $+.014$ \\
    Random few-shot (seed 1) & .553 & .608 & .418 & .529 & .533 & .531 & .526 & $-.007$ \\
    Random few-shot (seed 2) & .565 & .573 & .444 & .530 & .531 & .530 & .527 & $-.006$ \\
    \cmidrule(l){2-9}
    \textit{mean} & .571 & .596 & .434 & .536 & .539 & .538 & .534 & --- \\
    \textit{sd} & .023 & .019 & .014 & .012 & .012 & .012 & .012 & \\
    \midrule
    \quad + BM25 retrieval & .587 & .639 & .515 & .575 & .591 & .583 & .581 & $+.047$ \\
    \quad\quad + MMR ($\lambda = 0.5$) & \textbf{.611} & \textbf{.645} & .516 & \textbf{.588} & .599 & \textbf{.593} & \textbf{.591} & $+.057$ \\
    \quad\quad\quad + completeness pass & .565 & .632 & \textbf{.519} & .550 & \textbf{.600} & .574 & .572 & $+.038$ \\
    \bottomrule
  \end{tabular}
\end{table}

Table~\ref{tab:results} reports macro Precision, Recall, and F$_1$ over all 19 DBpedia--WebNLG domains and contextualises NEF against published systems on the same task. 
We group prior work along three axes: zero-shot extractors and LLMs (REBEL, Vicuna, Alpaca-LoRA), fine-tuned sequence-to-sequence models (the T5 family of~\cite{meng2025domain} and a fine-tuned REBEL), and in-context few-shot baselines~\cite{freeman2024ontology} that share our paradigm. 
The closest comparable, sharing both the underlying model and the 6-shot configuration, is the prompt-tuned GPT-4o setup of~\cite{freeman2024ontology} at 0.570 macro F$_1$.

NEF reaches macro F$_1$ of \textbf{0.628}, an absolute improvement of $+5.8$ points (a $+10.2\%$ relative gain) over that closest comparable, and a substantially larger margin over every fine-tuned and zero-shot baseline in the table. 
The improvement comes despite using exactly the same model and shot count: the gains stem from per-sentence retrieval (Section~\ref{sec:fewshot}), the agentic grounding mechanism built into Stage~2 of Section~\ref{sec:approach:el}, and the DBpedia--WebNLG entity-vs.-literal decision rule of Section~\ref{sec:adapt}, none of which the comparable GPT-4o baseline exploits. 
Of the 2{,}014 test sentences only twelve (0.6\,\%) returned an empty triple set due to malformed JSON in the LLM response; we treat these as zero-triple predictions in all reported scores rather than re-running them, to keep the protocol single-pass.

\begin{table}[t]
\centering
\caption{Macro Precision, Recall, and F$_1$ on the Text2KGBench DBpedia--WebNLG test set (19 ontologies, 2{,}014 sentences). All numbers are macro averages over the 19 domains. Best per column in bold.}
\label{tab:results}
\setlength{\tabcolsep}{6pt}
\begin{tabular}{llccc}
\toprule
System & Approach & P & R & F$_1$ \\
\midrule
REBEL (zero-shot, 2-beam)~\cite{freeman2024ontology}   & zero-shot extractor      & 0.070 & 0.060 & 0.060 \\
Alpaca-LoRA~\cite{mihindukulasooriya2023text2kgbench}  & zero-shot LLM            & 0.320 & 0.230 & 0.250 \\
Vicuna~\cite{mihindukulasooriya2023text2kgbench}       & zero-shot LLM            & 0.340 & 0.270 & 0.300 \\
T5-Small~\cite{meng2025domain}                         & fine-tuned seq2seq       & 0.369 & 0.371 & 0.370 \\
T5-Base~\cite{meng2025domain}                          & fine-tuned seq2seq       & 0.381 & 0.383 & 0.382 \\
T5-Large~\cite{meng2025domain}                         & fine-tuned seq2seq       & 0.389 & 0.390 & 0.389 \\
REBEL (1-beam, fine-tuned)~\cite{freeman2024ontology}  & fine-tuned extractor     & 0.460 & 0.370 & 0.390 \\
GPT-3.5 Turbo, 5-shot~\cite{freeman2024ontology}       & in-context, prompt-tuned & 0.520 & 0.510 & 0.510 \\
GPT-4o, 6-shot~\cite{freeman2024ontology}              & in-context, prompt-tuned & 0.600 & 0.560 & 0.570 \\
\midrule
\textbf{NEF (ours, GPT-4o, 6-shot)} & in-context + agentic  & \textbf{0.628} & \textbf{0.630} & \textbf{0.628} \\
\bottomrule
\end{tabular}
\end{table}

\subsection{Per-Domain Breakdown}
\label{sec:per-domain}

Performance is far from uniform across the 19 ontologies (Table~\ref{tab:per-domain}). 
Six domains exceed macro F$_1$~$\geq 0.70$, led by \textsf{14\_writtenwork} (0.768), \textsf{13\_food} (0.765), and \textsf{19\_film} (0.753), and 13 of 19 domains beat the prior 0.57 baseline outright. 
The four hardest domains -- \textsf{12\_monument} (0.370), \textsf{2\_musicalwork} (0.443), \textsf{7\_company} (0.494), \textsf{10\_comicscharacter} (0.519) -- pull the macro down by roughly 4--5 points; for \textsf{12\_monument} in particular, the test split contains only 19 sentences, so a handful of literal-formatting mismatches translates into a large F$_1$ swing.

\begin{table}[t]
\caption{Per-domain macro Precision, Recall, and F1 for NEF, sorted by F1.
$N$ is the number of test sentences per domain.}
\label{tab:per-domain}
\centering\small
\setlength{\tabcolsep}{4pt}
\begin{tabular}{lrrrr@{\hskip 2em}lrrrr}
\toprule
Domain & $N$ & P & R & F1 & Domain & $N$ & P & R & F1 \\
\midrule
14\_writtenwork & 127 & 0.767 & 0.769 & 0.768 & 17\_artist & 84 & 0.615 & 0.603 & 0.609 \\
13\_food & 153 & 0.734 & 0.799 & 0.765 & 1\_university & 71 & 0.575 & 0.636 & 0.604 \\
19\_film & 127 & 0.740 & 0.767 & 0.753 & 5\_athlete & 107 & 0.586 & 0.569 & 0.577 \\
16\_city & 217 & 0.728 & 0.768 & 0.747 & 18\_scientist & 149 & 0.564 & 0.557 & 0.561 \\
9\_astronaut & 68 & 0.748 & 0.713 & 0.730 & 11\_meanoftransp. & 92 & 0.528 & 0.518 & 0.523 \\
6\_politician & 135 & 0.733 & 0.712 & 0.722 & 10\_comicschar. & 36 & 0.524 & 0.514 & 0.519 \\
3\_airport & 79 & 0.739 & 0.705 & 0.721 & 7\_company & 56 & 0.503 & 0.484 & 0.494 \\
8\_celestialbody & 72 & 0.710 & 0.704 & 0.707 & 2\_musicalwork & 209 & 0.435 & 0.450 & 0.443 \\
15\_sportsteam & 110 & 0.703 & 0.656 & 0.679 & 12\_monument & 19 & 0.344 & 0.400 & 0.370 \\
4\_building & 103 & 0.659 & 0.638 & 0.648 & \textbf{Macro avg} & \textbf{2{,}014} & \textbf{0.628} & \textbf{0.630} & \textbf{0.628} \\
\bottomrule
\end{tabular}
\end{table}

\subsection{Discussion} 

First, NEF's gains over the matched GPT-4o baseline come almost entirely from changes outside the model -- per-sentence BM25+MMR retrieval (which adapts the in-context demonstrations to each test sentence and its predicates) and the agentic surface-form grounding loop with self-correction (which fixes both hallucinated entity surface forms and the entity-vs-literal decision that DBpedia--WebNLG inherits from DBpedia's own conventions); Table~\ref{tab:ablation} isolates the retrieval contribution.
Second, the residual error is dominated by failure modes the model cannot solve from text alone: per-entity literal-vs-URI choices that follow DBpedia's storage idiosyncrasies rather than any textual cue (e.g.\ \texttt{country: "India"} for some universities, \texttt{country: India} for others), and unit-normalisation conventions where the gold value differs from a faithful sentence reading (e.g.\ \texttt{125800.0~(millimetres)} when the sentence states ``125.8 metres''); a few small domains, notably \textsf{12\_monument} with only 19 test sentences, also magnify per-sample variance. 
Third, the agentic design carries a cost: each sentence triggers up to three LLM calls (extraction, optional reformulation, disambiguation), but parallelisation and bounded redirect chasing in the surface-form index lookup keep end-to-end wall-clock comparable to single-pass baselines on a typical workstation. 
Finally, NEF's architecture is benchmark-agnostic -- the only DBpedia-specific components are the surface-form index and property vector store, which can be swapped for an analogous structure built from any other KG -- so the same pipeline should transfer to Wikidata-TekGen and similar tasks with no methodological changes; the most promising next direction we did not pursue is predicate-aware retrieval that biases the few-shot pool toward training examples covering the predicates a sentence is most likely to need, which our error analysis suggests would primarily help the under-extracted domains.

\section{Conclusion} 
\label{sec:conclusion}

We presented the Neural Extraction Framework (NEF), a hybrid neural-symbolic pipeline for augmenting DBpedia with ontology-grounded RDF triples extracted from unstructured text. By decomposing the task into LLM-based extraction, deterministic entity linking through a surface-form index, embedding-based predicate retrieval, and ontology-aware disambiguation, NEF keeps the extraction process auditable while constraining hallucinating models to grounded candidate selection rather than unconstrained URI fabrication. On the Text2KGBench DBpedia--WebNLG benchmark, this design reaches a macro F$_1$ of 0.628, improving over the matched GPT-4o six-shot baseline (0.570) and outperforming all other systems in our comparison. The gains are especially visible in domains such as \textsf{writtenwork}, \textsf{food}, \textsf{film}, and \textsf{city}, while the remaining errors are concentrated in cases shaped by DBpedia-specific literal-vs-entity choices, unit-normalisation conventions, and small-domain variance.

These results suggest that NEF's improvements come primarily from the surrounding pipeline design rather than from the base model alone: per-sentence retrieval, surface-form grounding, and bounded self-correction on grounding misses together yield a stronger system than prompt tuning by itself. Looking ahead, the modular design makes it straightforward to plug in stronger extractors, larger surface-form and embedding indices, and predicate-aware retrieval strategies, while extensions such as calibrated abstention and provenance-aware KG merging could make the framework even more useful in production settings.

\section*{Credits and Declaration of use of Generative AI}

This manuscript was edited with the help of OpenAI Prism to reformulate sentences and perform proof-reading. The authors take full responsibility on the veracity and accuracy of its content.
This research was partly funded through DBpedia's participation in Google Summer of Code, from the 2021 edition through the 2026 edition.

\bibliographystyle{splncs04}
\bibliography{references}

\end{document}